\pdfoutput=1
\def\preprintbuild{}
\documentclass[10pt]{article}
\ifdefined\preprintbuild
  \usepackage[preprint]{tmlr}
\else
  \usepackage{tmlr}
\fi
\usepackage{amsmath,amssymb,booktabs,graphicx,microtype}
\usepackage[colorlinks=true,citecolor=blue,urlcolor=blue,linkcolor=blue]{hyperref}
\usepackage{url}
\usepackage{placeins}
\usepackage{needspace}
\newif\ifanon
\ifdefined\preprintbuild\anonfalse\else\anontrue\fi
\newcommand{\artifactid}[1]{\ifanon\emph{withheld for anonymous review}\else\texttt{#1}\fi}
\title{Optimizer Choice at Fixed Token and Time Budgets\\in Small Transformer and Mamba-2 Language Models}
\author{\name Kavin Ravi \email kravi@chapman.edu \\
      \addr Chapman University}
\begin{document}
\maketitle
\begin{abstract}
Optimizer comparisons for language-model pretraining depend on the tuning
protocol, the training budget, and whether cost is counted in tokens or in
time. We compare AdamW, Muon, Shampoo, and sampled-Fisher K-FAC on
Transformer and Mamba-2 language models with about 150M and 300M
parameters. Each advanced optimizer acts on the same hidden linear
matrices, and an AdamW fallback updates the remaining parameters. The
protocol was frozen before the final runs: 376 calibration runs select
configurations at 67.1M training tokens, and 48 final runs train on 536.9M
FineWeb-Edu tokens with three paired seeds. Under this protocol no advanced
arm has lower validation loss than AdamW at AdamW's completion time.
K-FAC's mean Mamba-2 validation loss is lower by 0.0010 and 0.0055
nats/token at 1.98 and 2.85 times the training time, with test differences
of mixed sign. Muon leads AdamW by 0.87 nats/token
on both Transformers at the selection budget and finishes 0.2233 behind on
the 300M Transformer. Nine post hoc runs examine Muon's weight
decay. Decoupled decay is multiplied by the learning rate, so the untuned
coefficient of 0.1 shrinks Muon's matrices 7 to 200 times as fast per update
as AdamW's. Rescaling Muon's coefficient to equalize that rate, with nothing
else retuned, puts Muon 0.1186 nats/token ahead of AdamW on the 300M
Transformer over three seeds, and 0.0715 ahead at AdamW's completion time.
On one seed each, the same change puts Muon 0.1564 ahead on the 150M
Transformer and within 0.02 of AdamW on both Mamba-2 models.
The frozen protocol's Muon result therefore reflects its decay setting and
its short selection budget. Calibration consumed 35\% of the 658 recorded
GPU-hours.
\end{abstract}

\section{Introduction}
An optimizer can reduce the number of training tokens needed for a given
loss while increasing the time needed to reach it. This distinction matters
for matrix preconditioners, whose updates may require curvature estimation,
matrix products, or eigendecompositions. It also matters when transferring an
optimizer between attention and state-space models, because similarly sized
models contain matrices with different shapes and computational roles.

AdamW supplies an adaptive coordinate-wise baseline
\citep{kingma2015adam,loshchilov2019adamw}. Muon transforms matrix-valued momentum through
approximate orthogonalization \citep{jordan2024muon,liu2025muon}.
Shampoo uses gradient-derived matrix factors \citep{gupta2018shampoo}, while
K-FAC approximates the Fisher matrix with Kronecker factors
\citep{martens2015kfac}. Their different costs and update geometries
motivate comparing complete loss trajectories against both tokens and time.

The question is also conditional on hyperparameter search.
\citet{choi2020comparisons} show that optimizer rankings are sensitive to
the search space and tuning protocol. We therefore separate pilot checks,
configuration selection, longer horizon checks, and final replications. We
record the full tuning cost and fix the selected configurations before the
final seeds begin.

We compare the four optimizers on two architectures at two parameter
scales, under a common parameter assignment, and report complete loss
curves against tokens, training time, and active trainer time. The
findings are as follows.
\begin{itemize}\setlength{\itemsep}{2pt}
\item Under the frozen protocol, no advanced arm has lower validation loss
than AdamW at AdamW's completion time. K-FAC's validation gains on Mamba-2
are at most 0.0055 nats/token, take two to three times the training time,
and have paired test differences of mixed sign
(Section~\ref{sec:time}).
\item Rankings depend on the budget at which they are read. Muon is ahead
of AdamW in all four models at the 67.1M-token selection budget and behind
in three of the four at 536.9M tokens (Section~\ref{sec:horizon}).
\item Muon's deficit disappears when its weight decay is rescaled. The protocol gave every
advanced arm a decay coefficient of 0.1 and did not tune it, and decoupled
decay scales with the learning rate. Nine post hoc runs test this.
Rescaling only this coefficient moves Muon from 0.2233 nats/token behind
AdamW to 0.1186 ahead on the 300M Transformer, where it stays ahead at
AdamW's completion time. On one seed per size, the same change brings Muon
level with AdamW on Mamba-2 (Section~\ref{sec:followup}).
\item Calibration accounts for 35\% of the recorded compute, and Shampoo
and K-FAC take 1.4 to 5.3 times AdamW's training time per run in this
implementation (Sections~\ref{sec:time} and~\ref{sec:cost}).
\end{itemize}
The frozen comparison and the post hoc correction are reported side by
side, because the first on its own would misstate Muon.

\section{Related work and scope}
AlgoPerf formalizes time-to-result comparison under fixed workloads and
hardware, with explicit treatment of completion targets and tuning
\citep{dahl2023benchmarking}. Our study uses a narrower set of language
models and reports both full loss trajectories and targets fixed before
the final replications.

Two recent benchmarks study optimizer rankings for language-model
pretraining at larger budgets. \citet{wen2025fantastic} tune ten optimizers
at four model scales from 0.1B to 1.2B parameters and at one to eight times
the compute-optimal data-to-model ratio. They report that the fastest
optimizers, including Muon and SOAP, use matrix preconditioners, that the
speedup over tuned AdamW shrinks from 1.4 times at 0.1B parameters to
1.1 times at 1.2B, and that rankings at intermediate checkpoints can flip
before the target budget because of learning-rate decay.
\citet{semenov2025benchmarking} vary model size, batch size, and training
duration, and find that a larger weight decay helps short runs while a decay
of 0.1 is better for long ones. Our runs are much shorter than these
benchmarks' budgets, at 1.8 to 3.5 training tokens per parameter, and our
calibration selects configurations at one eighth of the final budget.
Section~\ref{sec:horizon} measures how far the selected configurations'
rankings move between those budgets.

Transformers use attention to mix sequence information
\citep{vaswani2017attention}. Mamba-2 \citep{dao2024mamba2} extends the
selective state-space model Mamba \citep{gu2023mamba} through structured
state-space duality. Our models follow these architecture families but
are specific, parameter-matched implementations. Their normalization,
position representations, and depth differ, so cross-architecture loss
differences reflect the complete model configurations.

Muon already has evidence from large language-model training.
\citet{liu2025muon} identify weight decay and a per-parameter update scale
as the two techniques needed to scale it; their scale gives Muon the
learning rate and decay of AdamW. Section~\ref{sec:followup} tests the role
of Muon's decay in our setting. More directly, \citet{battalov2026mamba} study Muon's
assignment to Mamba-2 input and output projections and find that assignment
matters, with output-only updates providing the stronger result in their
experiments. They retain AdamW on the other parameter groups. Our Mamba-2
arms apply each advanced optimizer to both projections, extending the
comparison to a common assignment policy across optimizer families and
two parameter scales.

Shampoo and K-FAC both exploit matrix structure, but their statistics have
different meanings. Shampoo's factors summarize gradients; K-FAC's factors
approximate curvature associated with the predictive distribution. We
include K-FAC to represent an approximate natural-gradient method. The
related method SOAP applies Adam in a Shampoo-derived eigenbasis
\citep{vyas2025soap}. Our four-optimizer comparison uses a common AdamW
fallback to control the treatment of parameters outside the selected
matrix set.

\section{Methods}
\subsection{Objective, data, and evaluation}
For a packed token block $x_{1:L+1}$, training minimizes next-token
cross-entropy,
\begin{equation}
  \mathcal L(\theta;x)
  =-\frac{1}{L}\sum_{i=1}^{L}
       \log p_\theta(x_{i+1}\mid x_{1:i}),
  \qquad L=2048.
\end{equation}
Loss is reported in nats per target token. Blocks reset the available
context; an EOS token separates documents within the packed stream.
Context can extend across EOS within a block, subject to causality.

The corpus is a fixed artifact prepared from the \texttt{sample-10BT}
subset of FineWeb-Edu \citep{penedo2024fineweb}, at dataset revision
\texttt{87f09149ef4734204d70ed1d046ddc9ca3f2b8f9}.
Preparation shuffles source shards with seed 3619. A SHA-256 hash of
NFC-normalized, whitespace-normalized document text assigns documents to
train, validation, and test with nominal probabilities 98/1/1. Documents
with identical normalized text receive the same split. Preparation fills
fixed token quotas and may truncate
the final document in a split.

All models share a frozen 50,000-token byte-level BPE tokenizer with NFC
normalization. The tokenizer predates this study. The code that produced it
specifies about 2 GiB of streamed FineWeb text, but the run that fitted it
left no record of the documents used, so it may have seen text that falls
in our validation or test splits. Every arm shares the tokenizer, and any
such exposure is common to all optimizers.
The artifact contains 536,870,913 training tokens
and 1,048,577 tokens in each holdout, including the extra target token.
Each run uses the first 262,144 validation targets at initialization and
every 128 updates. Final evaluation uses the first 262,144 test targets
once, after training. Configuration selection uses validation loss.

\subsection{Models and common parameter assignment}
Table~\ref{tab:models} gives exact parameter counts. The Transformer uses
pre-normalized residual blocks, learned position embeddings, query/key
RMS normalization, causal scaled-dot-product attention, and a GELU feedforward
layer of width $4d$. The two sizes use width/depth pairs $(768,16)$ and
$(1024,20)$, with 12 and 16 attention heads. Mamba-2 uses widths 768 and
1024 with 30 and 38 residual mixer blocks, respectively, RMS normalization,
expansion factor 2, state dimension 128, head dimension 64, convolution
width 4, and scan chunk size 256. Both models tie token embeddings to the
language-modeling head and use no dropout.

\begin{table}[t]
\centering\small
\caption{Model sizes and routing. The matrix set receives the named advanced
optimizer; all remaining parameters receive AdamW. The AdamW control uses
AdamW on both sets.}\label{tab:models}
\begin{tabular}{lrrr}
\toprule
Model & Total parameters & Selected matrix parameters & Fallback share\\
\midrule
Transformer 150M & 153,271,808 & 113,246,208 & 26.11\%\\
Transformer 300M & 305,041,920 & 251,658,240 & 17.50\%\\
Mamba-2 150M & 151,360,368 & 112,619,520 & 25.60\%\\
Mamba-2 300M & 302,041,152 & 250,281,984 & 17.14\%\\
\bottomrule
\end{tabular}
\end{table}

Let $\mathcal P$ be the set of distinct parameter tensors, let
$\mathcal M\subset\mathcal P$ contain every non-head
\texttt{Linear.weight} parameter, and let
$\mathcal F=\mathcal P\setminus\mathcal M$.
The Transformer matrix set comprises the attention and feedforward
projections. The Mamba-2 set comprises both input and output projections.
Embeddings, normalization parameters, biases, and Mamba-2 convolution and
state parameters belong to $\mathcal F$. Assignment follows named modules.
The same partition is verified across
optimizers for each architecture and size.

The fallback's peak learning rate, second-moment decay, and weight decay
come from that model's selected full-model AdamW control. These settings
are frozen before advanced-optimizer calibration. Biases, vectors, and
parameters explicitly marked to exclude weight decay receive no decay.
The advanced matrix groups use decay 0.1. The selected 150M Transformer
AdamW control uses decay 0.01, so its comparison includes a matrix-decay
difference as part of the calibrated configuration. All other selected AdamW
controls use decay 0.1. Each update multiplies the decay coefficient by the
group's current learning rate, so a common coefficient does not give a
common shrinkage rate. The selected Muon learning rates are roughly 7 to 40
times the AdamW rates, so the per-update shrinkage $\eta\lambda$ of Muon's
matrices is 7 to 200 times that of the AdamW control's.
Calibration did not vary this coefficient for the advanced arms.
Section~\ref{sec:followup} examines its effect. Optimizer names in figures abbreviate the full
matrix-plus-AdamW configurations.

\subsection{Implemented updates}\label{sec:updates}
The following equations describe the pinned implementations used in this
experiment. Let $G_t$ be a
selected weight matrix's accumulated gradient after global raw-gradient
clipping at norm 1.0. Decoupled weight decay is applied to the parameter
update at the group's current learning rate.

\paragraph{AdamW.}
With first- and second-moment estimates $m_t$ and $v_t$ and their
bias-corrected versions $\widehat m_t,\widehat v_t$, the update is
\begin{equation}
 W_{t+1}=(1-\eta_t\lambda)W_t
       -\eta_t\frac{\widehat m_t}{\sqrt{\widehat v_t}+\epsilon}.
\end{equation}
The implementation uses $\beta_1=0.9$ and $\epsilon=10^{-8}$; calibration
selects $\beta_2$, peak learning rate, and decay. Fused and foreach updates
are disabled. The fallback implements the same coordinate-wise rule.

\paragraph{Muon.}
The pinned code accumulates $M_t=\mu M_{t-1}+G_t$ and forms the Nesterov
direction $U_t=G_t+\mu M_t$. For an $m$-by-$n$ matrix,
\begin{equation}
 W_{t+1}=(1-\eta_t\lambda)W_t
       -\eta_t\sqrt{\max(1,m/n)}\,\mathcal O_5(U_t),
\end{equation}
where $\mathcal O_5$ applies five quintic Newton--Schulz iterations to a
Frobenius-normalized matrix, using coefficients
$(3.4445,-4.7750,2.0315)$ and transposition when needed to operate on the
smaller Gram matrix. The calculation uses FP32 in this reference backend.
The result approximates a polar-factor direction and uses spectral shape
scaling.

\paragraph{Shampoo.}
The implementation maintains exponential moving averages
\begin{equation}
 A_t=\nu A_{t-1}+(1-\nu)G_tG_t^\top,\qquad
 B_t=\nu B_{t-1}+(1-\nu)G_t^\top G_t,\qquad \nu=0.999.
\end{equation}
The factors start at zero, with $\widehat A_t=A_t/(1-\nu^t)$ and
likewise for $\widehat B_t$. Let $\tau$ denote the most recent inverse-root
refresh. These factors produce the direction
\begin{equation}
 D_t=(\widehat A_\tau+\epsilon I)^{-1/4}
      G_t(\widehat B_\tau+\epsilon I)^{-1/4},
 \qquad \epsilon=10^{-8}.
\end{equation}
Factors update every step, while inverse roots are reused between
refreshes. Roots are computed by FP64 eigendecomposition and returned to
the parameter dtype. The largest permitted factor dimension is 8192;
all selected matrices fit within this limit.
When AdaGrad grafting \citep{anil2020scalable} is selected, $D_t$ is
rescaled to the Frobenius norm of the coordinate-wise AdaGrad direction. Momentum, when selected,
accumulates this direction as $V_t=\mu V_{t-1}+D_t$ before the parameter
update. This preconditioned direction supplies the matrix update; AdamW
updates the fallback parameters.

\paragraph{Sampled-Fisher K-FAC.}
At each scheduled curvature update, target tokens are sampled from the
model's predictive distribution under the observed training contexts.
An auxiliary backward pass collects layer activations $a_i$ and scaled
output gradients $g_i$ without changing the ordinary parameter gradients.
The token rows of each selected linear layer give factors
\begin{equation}
 A=\frac{1}{N}\sum_i a_i a_i^\top,\qquad
 S=\frac{1}{N}\sum_i g_i g_i^\top,\qquad F_W\approx A\otimes S.
\end{equation}
Here $g_i$ is the layer-output derivative of the mean sampled-label loss
multiplied by the number of rows, matching the code's mean-loss convention.
This Kronecker approximation for shared sequence weights omits cross-row
structure. Shared weights
require additional approximation choices beyond the original dense-layer
formulation \citep{eschenhagen2023shared}.
Factors use EMA coefficient 0.95, updated for each microbatch on a
curvature step. Factored damping gives
\begin{equation}
 D_t=(S+\gamma_S I)^{-1}G_t(A+\gamma_A I)^{-1},
 \qquad \gamma_A\gamma_S=\delta,
\end{equation}
For input and output dimensions $d_{\rm in}$ and $d_{\rm out}$, the
balancing factor is
$\pi=\sqrt{(\operatorname{tr}A/d_{\rm in})/
(\operatorname{tr}S/d_{\rm out})}$.
The implementation uses $\gamma_A=\pi\sqrt\delta$ and
$\gamma_S=\sqrt\delta/\pi$, with $\pi=1$ if either normalized trace
is nonpositive or nonfinite.
Factor and inverse refresh intervals are equal within each configuration.
The update accumulates $D_t$ with unnormalized momentum 0.9 and applies
it without a separate natural-gradient norm cap. Curvature labels and
training-data order use independent RNGs.

All arms use activation checkpointing and accumulate each update from 16
single-sequence microbatches. The Mamba-2 arms use the same unfused
projection path, which exposes the module hooks needed by K-FAC.
The timing comparison therefore measures this shared execution path.

\subsection{Calibration and final training}
Sixteen pilots first establish executable training and checkpoint recovery.
The base calibration then gives each of the 16 model--optimizer arms
three configurations and six learning rates per configuration at 16,777,216 tokens with
seed 3619. Four initial rates are followed by two wider rates, one third of
the minimum and three times the maximum. The best two candidates receive
fresh runs at 67,108,864 tokens with seeds 1337 and 7331; mean terminal
validation loss selects the winner. Each selected configuration receives a
268,435,456-token horizon check with seed 9001.

The configurations vary AdamW's $\beta_2$ and decay, Muon's momentum,
Shampoo's grafting, momentum, and refresh interval, and K-FAC's damping
and refresh interval. These hyperparameters vary jointly within the
tested configurations. Appendix~\ref{app:search} records
the grids and final settings. Every candidate starts from scratch, with
its schedule defined for the assigned token budget.

Two Shampoo arms, Transformer 150M and Mamba-2 300M, selected rates at the
lower boundary. A documented follow-up tested two lower rates with both
confirmation seeds, adding eight runs. Both original winners remained
selected. Thus the base search budgets are equal in tokens and seeds,
but the completed calibration is unequal by eight additional Shampoo
runs. The reported compute totals include the extension.

The horizon rule proposes 536,870,912 final tokens if the median
second-half validation improvement across arms is at least 0.05 nats/token.
The observed median improvement of 0.3144 met the prespecified criterion
for the larger final token budget.
The final seeds are 101, 202, and 303, disjoint from calibration seeds.
Within a model/seed pair, initial model hashes and data-order seeds are
identical across optimizers.

Every final run has 16,384 updates of 32,768 tokens, using microbatch 1 and
16 accumulation steps. A linear warmup covers 16,121,856 tokens, followed
by cosine decay to 10\% of peak rate. Training uses BF16 autocast with
FP32 parameters and state, TF32 disabled, and no repeated pass over the
prepared training blocks. Final checkpoints retain optimizer factors,
fallback moments, sampler position, RNGs, schedule position, and clocks.
Two runs were interrupted by a server outage and resumed from their last
committed checkpoints (Appendix~\ref{app:repro}).

\subsection{Timing and statistical summaries}
Each trial uses one RTX PRO 6000 Blackwell Server Edition GPU with 96 GB
memory. Two independent trials run concurrently on a shared four-GPU
university server. The final campaign uses PyTorch 2.10.0 with CUDA 12.8,
mamba-ssm 2.3.2.post1, and causal-conv1d 1.7.0;
Appendix~\ref{app:repro} lists driver versions. Compute costs
are reported separately for pilots, calibration, and final runs.

Training time sums synchronized update durations, including data transfer,
forward/backward computation, curvature passes, optimizer work, and any
in-update compilation. Active trainer time also includes evaluation,
checkpointing, and other trainer overhead. Both exclude queue waits and
offline time. Committed clocks omit computation discarded after an abrupt
interruption. The reported GPU-hours therefore cover the retained training
history and its recorded overhead. Shared host resources and scratch I/O
can affect timing.

For each architecture, size, and advanced optimizer $o$, we report the
seed-paired difference
\begin{equation}
 d_s^{(o)}=L_s^{(o)}(B)-L_s^{(\mathrm{AdamW})}(B),
 \qquad B=536{,}870{,}912,\quad s\in\{101,202,303\}.
\end{equation}
Negative differences favor $o$. Tables give arithmetic means and sample
standard deviations across seeds, including the SD of the paired
differences. These summaries describe variation across three training
seeds on the fixed data artifact.

Secondary loss targets are frozen from horizon results by rounding the
worst terminal loss within each model group upward to the next tenth.
The resulting targets are 4.5 and 4.3 for the Transformers, and 3.8 and 3.7
for Mamba-2. We record the first observed validation crossing at the
evaluation-grid resolution. An exploratory equal-time
summary interpolates each advanced arm's validation curve
at its paired AdamW run's terminal training time. This summary uses the
existing fixed-token schedules.

\section{Results}
\subsection{Terminal loss at a common token budget}
All 48 final runs completed the prescribed token budget with finite
terminal validation and test losses. Table~\ref{tab:terminal} reports
all 48 runs.
The optimizer ranking varies by architecture and size.

\begin{table}[t]
\centering\small
\caption{Terminal loss and runtime, averaged over three seeds. Loss entries
are mean $\pm$ sample SD in nats/token. Train h excludes evaluation and
checkpointing; Active h includes trainer overhead. All advanced arms include
the common AdamW fallback.}\label{tab:terminal}
\begin{tabular}{llllll}
\toprule
Model & Optimizer & Validation & Test & Train h & Active h \\
\midrule
Transformer 150M & AdamW & $3.6436 \pm 0.0056$ & $3.6875 \pm 0.0060$ & 2.59 & 2.70 \\
Transformer 150M & Muon & $3.6260 \pm 0.0019$ & $3.6777 \pm 0.0024$ & 2.91 & 3.00 \\
Transformer 150M & Shampoo & $3.6759 \pm 0.0047$ & $3.7185 \pm 0.0026$ & 3.88 & 4.07 \\
Transformer 150M & K-FAC & $4.0699 \pm 0.0068$ & $4.1120 \pm 0.0053$ & 3.86 & 4.05 \\
Transformer 300M & AdamW & $3.4381 \pm 0.0045$ & $3.4715 \pm 0.0046$ & 3.19 & 3.34 \\
Transformer 300M & Muon & $3.6615 \pm 0.0082$ & $3.7076 \pm 0.0066$ & 3.79 & 3.92 \\
Transformer 300M & Shampoo & $3.6158 \pm 0.0084$ & $3.6587 \pm 0.0099$ & 16.78 & 17.09 \\
Transformer 300M & K-FAC & $3.8748 \pm 0.0038$ & $3.9087 \pm 0.0043$ & 6.13 & 6.50 \\
Mamba-2 150M & AdamW & $3.4069 \pm 0.0039$ & $3.4638 \pm 0.0055$ & 6.71 & 6.82 \\
Mamba-2 150M & Muon & $3.5268 \pm 0.0035$ & $3.5926 \pm 0.0045$ & 7.12 & 7.23 \\
Mamba-2 150M & Shampoo & $3.4648 \pm 0.0002$ & $3.5235 \pm 0.0012$ & 12.83 & 13.02 \\
Mamba-2 150M & K-FAC & $3.4059 \pm 0.0031$ & $3.4636 \pm 0.0033$ & 13.30 & 13.53 \\
Mamba-2 300M & AdamW & $3.3394 \pm 0.0015$ & $3.3877 \pm 0.0009$ & 8.29 & 8.46 \\
Mamba-2 300M & Muon & $3.3765 \pm 0.0008$ & $3.4347 \pm 0.0018$ & 9.14 & 9.29 \\
Mamba-2 300M & Shampoo & $3.5163 \pm 0.0041$ & $3.5770 \pm 0.0040$ & 11.63 & 12.06 \\
Mamba-2 300M & K-FAC & $3.3339 \pm 0.0031$ & $3.3872 \pm 0.0039$ & 23.62 & 24.01 \\
\bottomrule
\end{tabular}

\end{table}

On the 150M Transformer, Muon attains the lowest mean validation loss,
3.6260 versus AdamW's 3.6436. The paired difference is
$-0.0177\pm0.0038$ nats/token. Its test difference,
$-0.0098\pm0.0057$, has the same direction but is smaller.
Muon takes 1.13 times AdamW's training time. On the 300M Transformer,
AdamW has the lowest mean validation and test loss. Muon's validation
loss exceeds AdamW's by 0.2233; Shampoo and K-FAC also remain above
the baseline. The selected configurations therefore give different
optimizer rankings at the two Transformer sizes.
Section~\ref{sec:followup} traces Muon's deficit to its weight-decay
setting.

On Mamba-2, K-FAC has the lowest mean validation loss at both sizes.
The 150M difference is only $-0.0010\pm0.0019$ nats/token, and its
sign differs across seeds. At 300M, all three validation differences
favor K-FAC, with mean $-0.0055$ and paired SD 0.0021.
The test differences are substantially smaller:
$-0.0002\pm0.0023$ at 150M and $-0.0005\pm0.0035$ at 300M.
Both test comparisons have mixed signs across seeds. K-FAC's small mean
validation gains accompany test differences whose direction varies
with initialization.

With the main-study decay, Muon applied to both Mamba-2 projections
underperforms AdamW at the final token budget, by 0.1199 nats/token at 150M
and 0.0370 at 300M.
Shampoo also underperforms AdamW in all four model groups.
The selected Shampoo variants differ: Transformer 150M and Mamba-2 300M
use AdaGrad grafting, while Transformer 300M and Mamba-2 150M use
ungrafted updates. The Shampoo label groups these selected configurations;
their grafting, momentum, and refresh settings are listed in
Table~\ref{tab:settings}.

\begin{figure}[t]
\centering
\includegraphics[width=\linewidth]{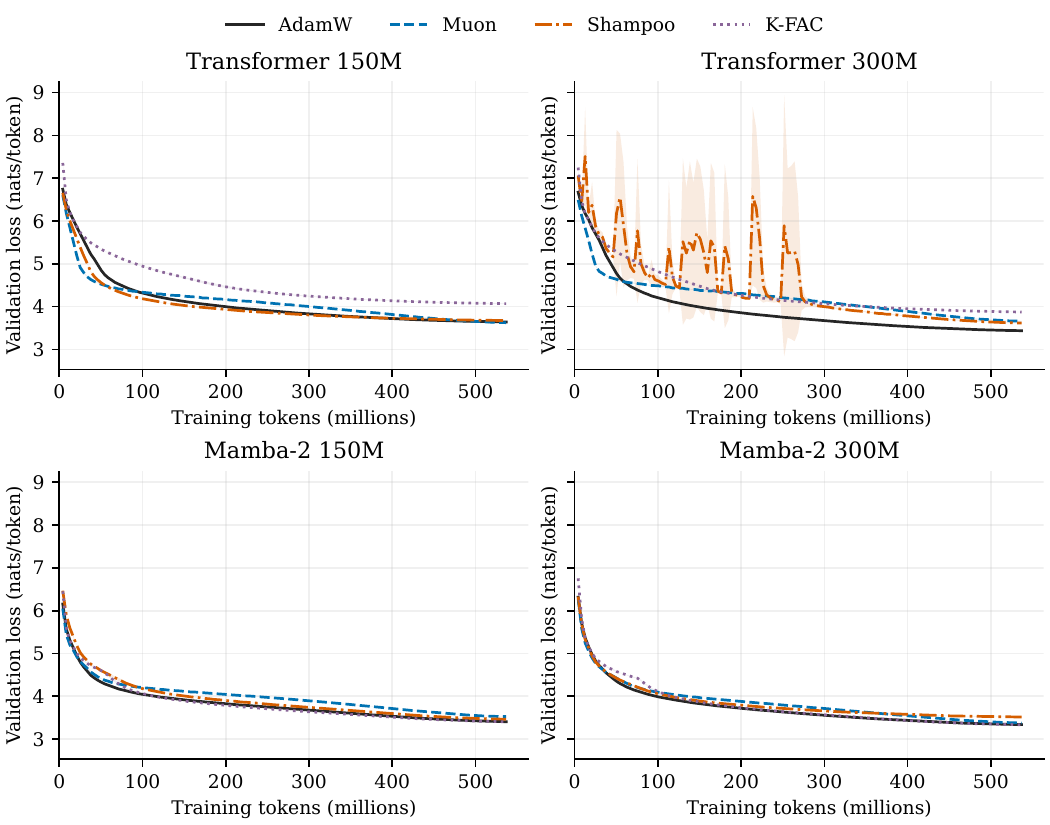}
\caption{Validation loss versus processed training tokens. Lines show the
mean over three seeds at common evaluation checkpoints; shading is one
sample SD across seeds. Curves start at the first post-update
validation, 4.19M tokens; initialization values are retained in the exported
data. All panels share the loss scale.}\label{fig:tokens}
\end{figure}

\subsection{Rankings move between the selection budget and the final budget}\label{sec:horizon}
Calibration selects each configuration by its terminal validation loss
after 67.1M tokens, one eighth of the final budget.
Table~\ref{tab:horizon} follows the selected configurations through every
budget at which they were run. Each entry comes from complete runs whose
warmup and cosine schedule span that budget, so the columns are separate
training runs, not checkpoints of one run.

\begin{table}[t]
\centering\small
\caption{Selected configurations at each training budget. AdamW rows give
mean terminal validation loss; the other rows give the paired difference
from AdamW in nats/token, where negative values favor the advanced arm.
The budgets use one, two, one, and three seeds respectively, shared with
the AdamW control at that budget. Selection used the 67.1M-token column.}\label{tab:horizon}
\begin{tabular}{llrrrr}
\toprule
Model & Optimizer & 16.8M & 67.1M & 268.4M & 536.9M \\
\midrule
T 150M & AdamW loss & 6.2142 & 4.9186 & 3.8629 & 3.6436 \\
T 150M & Muon & $-0.8595$ & $-0.8674$ & $-0.1604$ & $-0.0177$ \\
T 150M & Shampoo & $-0.0001$ & $-0.3003$ & $-0.0274$ & $+0.0322$ \\
T 150M & K-FAC & $-0.2098$ & $+0.3028$ & $+0.5653$ & $+0.4263$ \\
\midrule
T 300M & AdamW loss & 6.1659 & 4.8659 & 3.6907 & 3.4381 \\
T 300M & Muon & $-0.9649$ & $-0.8743$ & $+0.0400$ & $+0.2233$ \\
T 300M & Shampoo & $+0.0029$ & $-0.2256$ & $+0.0563$ & $+0.1776$ \\
T 300M & K-FAC & $-0.2631$ & $+0.2548$ & $+0.5176$ & $+0.4367$ \\
\midrule
M 150M & AdamW loss & 5.1098 & 4.1329 & 3.5588 & 3.4069 \\
M 150M & Muon & $-0.4067$ & $-0.1736$ & $+0.0363$ & $+0.1199$ \\
M 150M & Shampoo & $+0.0171$ & $+0.2392$ & $+0.1444$ & $+0.0579$ \\
M 150M & K-FAC & $-0.2538$ & $-0.0314$ & $+0.0037$ & $-0.0010$ \\
\midrule
M 300M & AdamW loss & 5.1716 & 4.1746 & 3.5328 & 3.3394 \\
M 300M & Muon & $-0.4086$ & $-0.1171$ & $-0.0221$ & $+0.0370$ \\
M 300M & Shampoo & $+0.1273$ & $+0.1669$ & $+0.1668$ & $+0.1769$ \\
M 300M & K-FAC & $-0.2474$ & $-0.0080$ & $-0.0016$ & $-0.0055$ \\
\bottomrule
\end{tabular}

\end{table}

At the selection budget Muon is ahead of AdamW in all four models, by
0.87 nats/token on both Transformers. At the final budget it is behind in
three of the four. Transformer Shampoo is also ahead at 67.1M tokens and
behind at 536.9M, and Transformer K-FAC is ahead only at the 16.8M-token
screen. The Mamba-2 K-FAC arms stay within 0.04 nats/token of AdamW from
67.1M tokens onward. The single-seed 268.4M-token checks already show
Muon behind AdamW on the 300M Transformer and the 150M Mamba-2. The
protocol used those checks only to choose the final budget, and kept the
configurations selected at 67.1M tokens.

\begin{figure}[t]
\centering
\includegraphics[width=\linewidth]{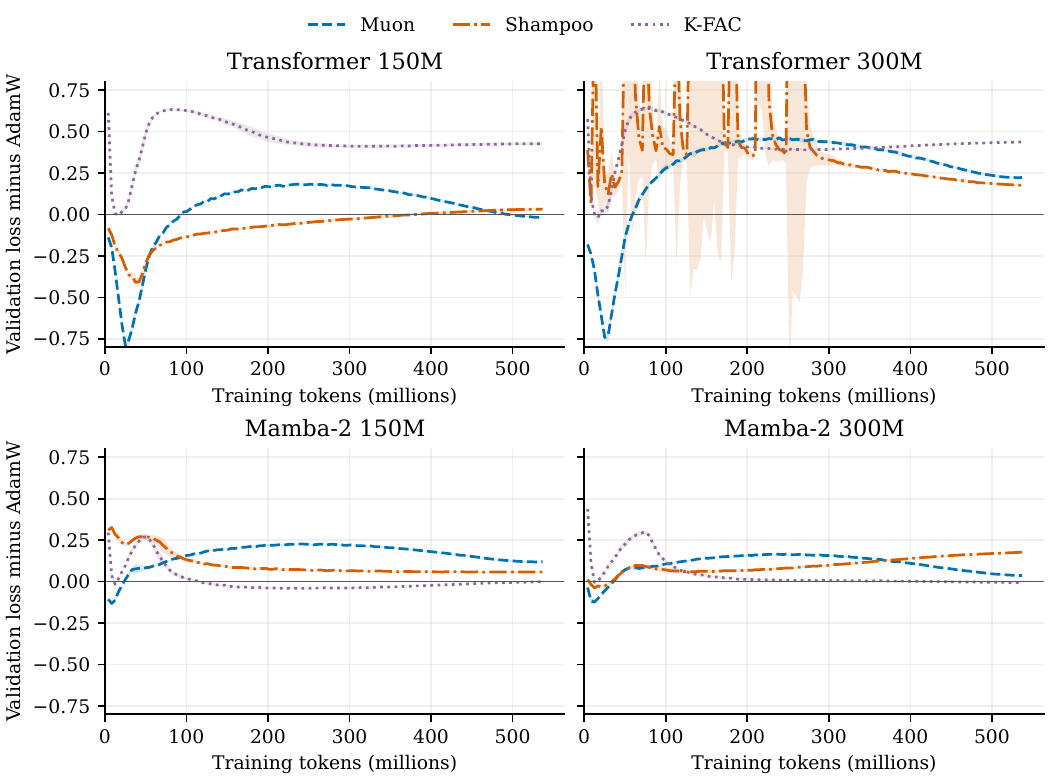}
\caption{Paired validation difference from AdamW during the final runs.
Lines are means over three seeds and shading is one sample SD. The vertical
axis is clipped at $\pm0.8$ nats/token; the 300M Transformer Shampoo
transients in Figure~\ref{fig:tokens} extend beyond it.}\label{fig:delta}
\end{figure}

Figure~\ref{fig:delta} shows the same reversal inside the final runs.
On both Transformers Muon is more than 0.7 nats/token ahead of AdamW after
25M tokens. It falls behind after about 60M tokens at 300M and 95M tokens at
150M, and is furthest behind near 240M tokens, by 0.46 and 0.18 nats/token.
It then recovers over the rest of training, and on the 150M Transformer it
passes AdamW again in the last 40M tokens. The Mamba-2 Muon arms follow
the same shape with a much smaller early lead, near 0.13. The terminal
differences in Table~\ref{tab:terminal} are therefore the endpoints of
curves that changed sign during the run. \citet{wen2025fantastic} report
that rankings at intermediate checkpoints can flip at larger scale.

\subsection{Post hoc follow-up: Muon's weight decay}\label{sec:followup}
The reversal is largest for Muon, which also has the largest learning rate.
Each update multiplies a matrix by $1-\eta_t\lambda$, so without gradient
updates a full run would shrink it by the factor
$\exp(-\lambda\sum_t\eta_t)$. Table~\ref{tab:decay} lists this exponent for
every selected configuration. It is 35.9 for Muon on the 300M Transformer
and 0.9 for its AdamW control. For the other three models it is 18.0, 18.0,
and 9.0 for Muon and 0.09, 2.7, and 0.9 for AdamW. Shampoo and K-FAC stay
at or below 2.7, except for Shampoo on the 300M Transformer at 9.0. In the
seed-101 terminal checkpoints, the
median spectral norms of the main-study Muon matrices are an order of
magnitude below those of the AdamW control (Appendix~\ref{app:norms}).

After the final results were known, we ran nine more full-budget Muon runs
to test whether this decay explains the reversal. They were not part of
the frozen plan. Each run copies the main-study Muon configuration for its
model and seed, with the same initialization, data order, fallback settings,
and training code, and changes only the fields listed in
Table~\ref{tab:followup}. The primary variant, \emph{matched decay}, sets
the matrix decay so that $\eta\lambda$ equals the AdamW control's. We fixed
this rule before starting any follow-up run. It runs with all three final
seeds on the 300M Transformer and with seed 101 on the other three models.
On the 300M Transformer, seed 101 also has a run with no matrix decay and a
run that keeps decay 0.1 and lowers the peak rate from 0.04 to 0.01.
On the 150M Mamba-2, one more matched-decay run restricts Muon to the
output projections, the assignment preferred by \citet{battalov2026mamba}.
No learning rate was retuned. The follow-up reuses the validation and test
prefixes already examined in the main study, so its test losses are not a
fresh held-out evaluation.

\begin{table}[t]
\centering\small
\caption{Post hoc Muon follow-up at the final budget. $\eta$ is the peak
matrix learning rate and $\lambda$ the matrix decay; the ratio column divides
Muon's $\eta\lambda$ by the AdamW control's. Loss differences are from the
paired AdamW run, as mean $\pm$ sample SD over three seeds or the seed-101
value for single-seed rows. The last column is the paired difference from
the main-study Muon run on the same seeds. The output-only row applies
Muon to the Mamba-2 output projections alone, with matched decay. Negative
values favor the listed variant.}\label{tab:followup}
\setlength{\tabcolsep}{3pt}
\begin{tabular}{llrrrrrrr}
\toprule
Model & Muon variant & $\eta$ & $\lambda$ & $\eta\lambda$ ratio & Seeds & $\Delta L_{\rm val}$ & $\Delta L_{\rm test}$ & $\Delta L_{\rm val}$ vs.\ main \\
\midrule
T 150M & Main study & 0.02 & 0.1 & 200 & 3 & $-0.0177 \pm 0.0038$ & $-0.0098 \pm 0.0057$ & -- \\
 & Matched decay & 0.02 & 0.0005 & 1.0 & 1 & $-0.1564$ & $-0.1587$ & $-0.1350$ \\
\midrule
T 300M & Main study & 0.04 & 0.1 & 40 & 3 & $+0.2233 \pm 0.0084$ & $+0.2361 \pm 0.0102$ & -- \\
 & Matched decay & 0.04 & 0.0025 & 1.0 & 3 & $-0.1186 \pm 0.0047$ & $-0.1194 \pm 0.0047$ & $-0.3419 \pm 0.0094$ \\
 & No decay & 0.04 & 0 & 0 & 1 & $-0.1042$ & $-0.1081$ & $-0.3319$ \\
 & Peak rate 0.01 & 0.01 & 0.1 & 10 & 1 & $-0.0612$ & $-0.0581$ & $-0.2889$ \\
\midrule
M 150M & Main study & 0.02 & 0.1 & 6.7 & 3 & $+0.1199 \pm 0.0017$ & $+0.1288 \pm 0.0070$ & -- \\
 & Matched decay & 0.02 & 0.015 & 1.0 & 1 & $-0.0159$ & $-0.0143$ & $-0.1377$ \\
 & Output only & 0.02 & 0.015 & 1.0 & 1 & $-0.0218$ & $-0.0244$ & $-0.1436$ \\
\midrule
M 300M & Main study & 0.01 & 0.1 & 10 & 3 & $+0.0370 \pm 0.0009$ & $+0.0470 \pm 0.0015$ & -- \\
 & Matched decay & 0.01 & 0.01 & 1.0 & 1 & $-0.0095$ & $-0.0069$ & $-0.0455$ \\
\bottomrule
\end{tabular}

\end{table}

\begin{figure}[t]
\centering
\includegraphics[width=\linewidth]{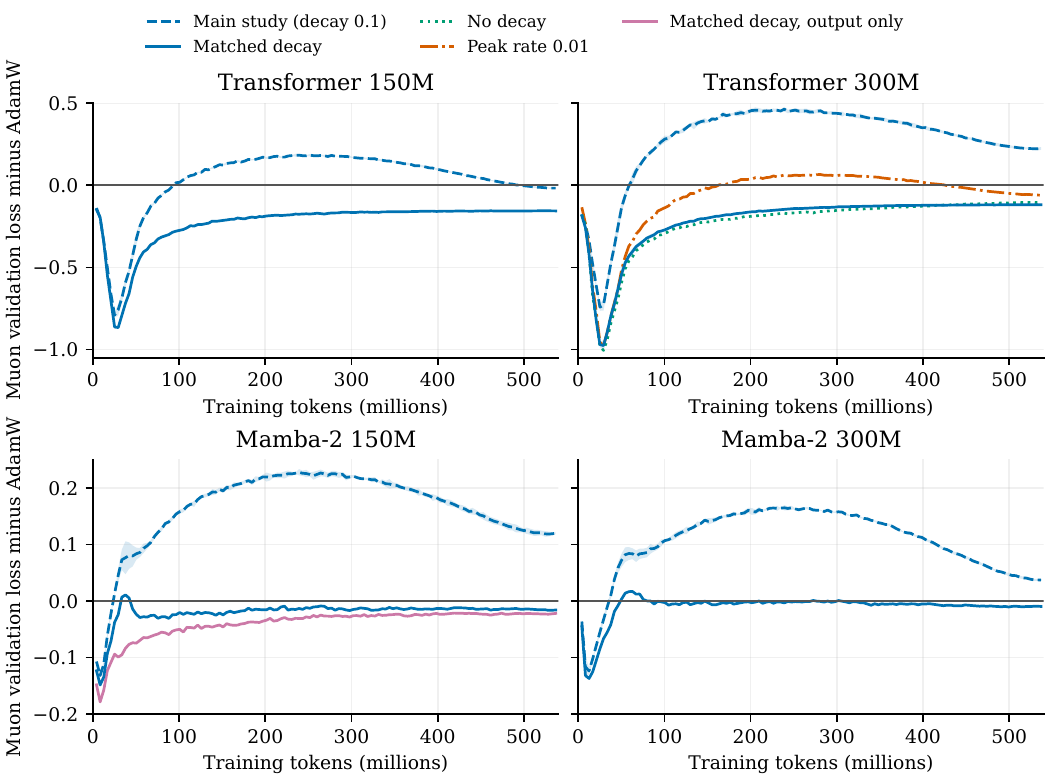}
\caption{Muon validation loss minus the paired AdamW run during training.
The dashed line is the main-study configuration averaged over three seeds.
Follow-up variants use the seeds listed in Table~\ref{tab:followup};
shading is one sample SD where three seeds are available. The two rows
use different vertical scales.}\label{fig:followup}
\end{figure}

Table~\ref{tab:followup} and Figure~\ref{fig:followup} give the results.
On the 300M Transformer, matched decay moves Muon's paired validation
difference from $+0.2233\pm0.0084$ to $-0.1186\pm0.0047$ nats/token, and
each of the three seeds finishes more than 0.11 ahead of its AdamW run. The
test difference is $-0.1194\pm0.0047$. The run with no matrix decay
finishes at $-0.1042$ on seed 101, where matched decay gives $-0.1136$.
On this seed, removing the decay entirely gives nearly the same result as
the matched coefficient. The no-decay run is behind the matched-decay run
at eight of the first nine evaluations, ahead from 42M to 453M tokens by up
to 0.03, and 0.0094 behind at the end. \citet{liu2025muon} describe a similar late
crossover at larger scale, where Muon without decay converges faster at
first and falls behind later.

The lower-rate run keeps decay 0.1, which leaves $\eta\lambda$ at 10 times
the AdamW control's. It finishes 0.0612 ahead of AdamW, 0.2889 below the
main-study run on that seed. Its path differs from the matched-decay runs.
It is behind AdamW from 164M to 424M tokens, by up to 0.0651, and moves
ahead only in the last fifth of training. At AdamW's completion time it is
0.0240 behind. On this seed, lowering the rate fourfold removes the deficit
at the final budget, with a smaller gain than rescaling the decay (0.2889
against 0.3414).

The single-seed runs on the other models move the same way. On the 150M
Transformer the matched-decay run is 0.1564 ahead of AdamW, where the
main-study Muon run on that seed is 0.0214 ahead. On the 150M Mamba-2 it is
0.0159 ahead, where the main-study run is 0.1218 behind, and on the 300M
Mamba-2 it is 0.0095 ahead, where the main-study run is 0.0360 behind. The
Mamba-2 leads are a tenth the size of the Transformer leads and rest on one
seed each, so the follow-up gives no seed variance for them. They exceed the
paired SDs of the main-study Mamba-2 Muon rows, 0.0017 and 0.0009, and are
at least twice the paired SD of the three-seed Transformer follow-up,
0.0047. We describe the Mamba-2 results as near parity, with a small lead
for Muon that needs replication. Restricting Muon to the output projections on the 150M Mamba-2
gives 0.0218 ahead, 0.0059 below the two-projection run on the same seed.
The direction agrees with \citet{battalov2026mamba}. The difference is
small, comes from one seed, and neither assignment had its learning rate
retuned.

Figure~\ref{fig:followup} shows when the runs separate. On the 300M
Transformer the matched-decay and main-study runs differ by more than 0.05
nats/token after 12.6M tokens, before warmup ends. The main-study runs
then lose ground to AdamW until about 240M tokens and recover part of it
afterward. The matched-decay Transformer runs are ahead of
AdamW at every evaluation. Their lead narrows during training: on the
300M Transformer it is 0.37 at 67M tokens, 0.22 at 134M, 0.14 at 268M, and
0.12 from 403M tokens to the end. How the two optimizers compare at longer
budgets is open. The two-projection Mamba-2 runs fall behind AdamW early,
by at most 0.017 near 63M tokens, and from 134M tokens onward they stay
between 0.025 ahead and 0.001 behind. The output-only run
is ahead at every evaluation, by 0.063 at 67M tokens and 0.022 at the end.

The terminal checkpoints are consistent with this account
(Appendix~\ref{app:norms}). The main-study Muon matrices end with median
spectral norms between 0.7 and 2.5, against 6.5 to 30 for the AdamW
control. With matched decay they end between 9 and 35 on the Transformers
and the Muon-updated Mamba-2 matrices end between 3.8 and 8.0. Muon's update to a matrix has a
spectral norm of order $\eta_t$ whatever the size of the matrix, so a
matrix held near norm one changes by a much larger fraction per update than
one near norm 20. The lower-rate run fits this reading. Its matrices end
between 0.6 and 1.8, as small as in the main study, but each of its updates
is a quarter the size, and it finishes 0.2889 below the main-study run.
Clipping frequency falls with the deficit in the matched-decay comparisons.
The main-study runs clip on 10.1\% of updates on the 300M Transformer
against 0.9\% with matched decay, and on 36.9\% against 1.2\% on the 150M
Transformer. The lower-rate run is a counterexample on one seed: it clips
on 43.8\% of updates and still finishes well below the main-study run. We did
not vary the relative update size independently of the decay, so this
reading is untested.

The decay coefficient does not change Muon's cost per update, so the
equal-time comparison of Section~\ref{sec:time} can be repeated. The
follow-up runs shared GPUs differently from the main study, so we place
each follow-up evaluation on the clock of the main-study Muon run with the
same seed. At the paired AdamW completion time, matched-decay Muon is
$0.0715\pm0.0022$ nats/token ahead on the 300M Transformer and 0.1360 ahead
on the 150M Transformer. The Transformer follow-up runs did not share a
device, and their own clocks give 0.0685 and 0.1350. On Mamba-2 the matched-decay run is 0.0019
ahead at 150M and 0.0189 behind at 300M, and the output-only run, placed on
the same two-projection clock, is 0.0098 ahead. On the main-study clocks
the Mamba-2 runs are within 0.02 of AdamW in either direction at equal
time. Appendix~\ref{app:followup} gives their own-clock values.

These runs were chosen after the final results were known. The matched-decay
runs change one coefficient without retuning the learning rate or momentum
for it. They do not provide a tuned Muon configuration, and the matched
coefficient is not claimed to be the best one. They do show that the
main-study Muon rows of Table~\ref{tab:terminal} reflect the decay setting.

\subsection{Time changes the practical comparison}\label{sec:time}
\begin{figure}[t]
\centering
\includegraphics[width=\linewidth]{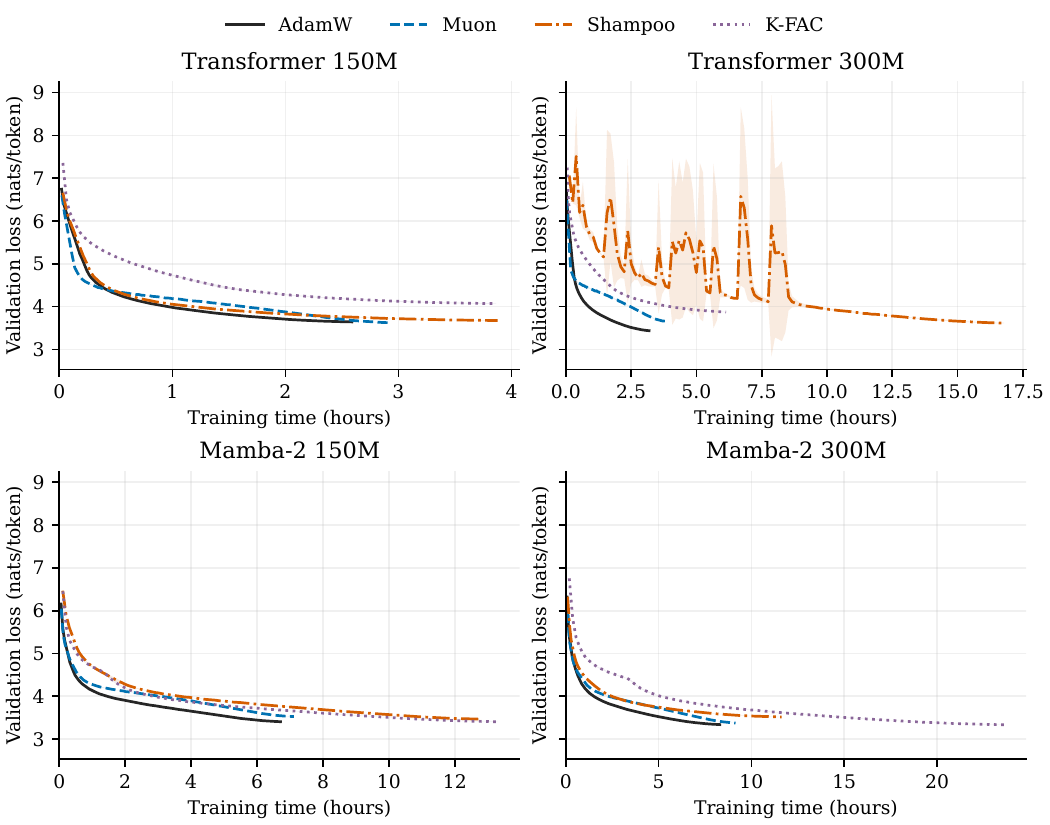}
\caption{The same validation checkpoints plotted against training time.
Each point uses mean elapsed training time and mean loss at a common token
count; shading remains seed SD at that token count. Time axes differ across
panels to show each model's full horizon. Each curve ends at its measured
token budget.}\label{fig:time}
\end{figure}

The final campaign records 407.3 GPU-hours inside training updates and
417.2 active trainer GPU-hours. K-FAC's Mamba-2 training times are
13.30 and 23.62 hours per run, compared with AdamW's 6.71 and 8.29.
Its paired training-time ratios are therefore 1.98 and 2.85.
The cost of the small validation improvements is visible in the time
curves in Figure~\ref{fig:time}.

\begin{figure}[t]
\centering
\includegraphics[width=\linewidth]{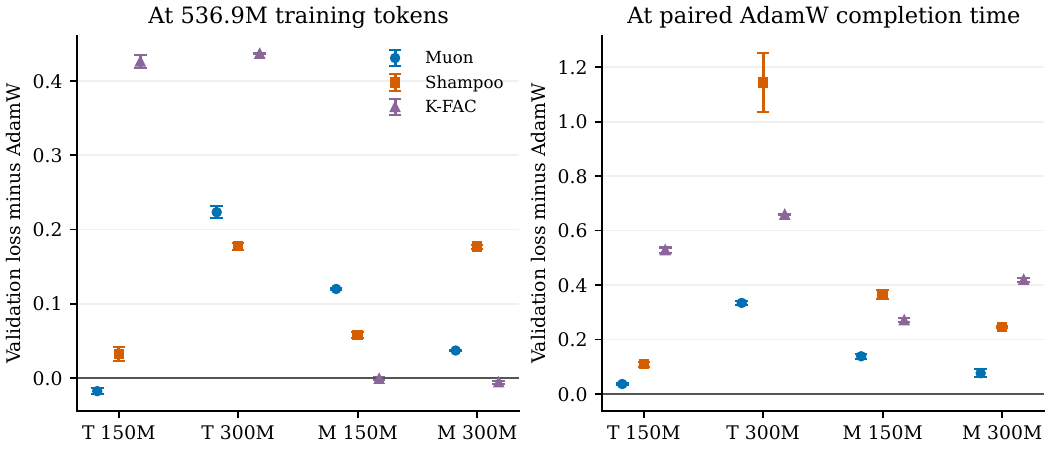}
\caption{Paired validation differences from AdamW. Points are mean
differences across three seeds and error bars are their sample SD.
T and M denote Transformer and Mamba-2. The left panel compares the
terminal token budget; the right panel is an exploratory comparison at each
paired AdamW run's completion time using linear interpolation between
observed validation checkpoints. Positive values favor AdamW.
The two panels use different vertical scales.}\label{fig:paired}
\end{figure}

At the paired AdamW completion times, all advanced arms of the main study
have higher validation loss, as summarized in Figure~\ref{fig:paired}. The
matched-decay Muon runs of Section~\ref{sec:followup} are the exception on
both Transformers, and on the main-study Muon clocks they are within 0.02
of AdamW on Mamba-2. The mean
equal-time differences for Mamba-2 K-FAC are 0.2710 and 0.4195 nats/token,
despite its lower terminal validation means at equal tokens. On the
150M Transformer, Muon's equal-time difference is $+0.0365$, reversing
its final token-budget advantage. This is a comparison of points on
the observed fixed-token trajectories. At that time AdamW has finished its
cosine decay, while each slower arm is still partway through its own
schedule at a higher learning rate. The comparison therefore shows what the
fixed-token schedules deliver in a fixed time. A schedule tuned to end at
that time might serve the slower arms better; we did not run one.

The time-to-target results also show that the chosen threshold matters.
All 48 runs reach their frozen targets. For Transformer 150M, Muon reaches
loss 4.5 after 55.9M tokens and 0.304 training hours on average, versus
75.5M tokens and 0.364 hours for AdamW. Thus Muon is faster at this
earlier, easier threshold even though it is worse at AdamW's completion
time. For Mamba-2 150M, K-FAC reaches loss 3.8 with fewer tokens than
AdamW, 195.7M versus 216.7M, but requires 4.85 versus 2.73 hours.
At 300M it reaches loss 3.7 with slightly more tokens and substantially
more time. Appendix~\ref{app:targets} reports every arm.

Across architectures, the Mamba-2 AdamW runs have lower final loss than
the similarly sized Transformer AdamW runs, but take 2.59 and 2.60
times as much training time at the two sizes. The 300M Transformer reaches
mean validation loss 3.4381 in 3.19 training hours, and the 150M Mamba-2
reaches 3.4069 in 6.71 hours. The larger Transformer thus comes within
0.04 nats/token of the smaller Mamba-2 in less than half the time.

\subsection{Transient behavior and clipping}
The training trajectories differ substantially before their final evaluations.
The ungrafted 300M Transformer Shampoo runs exhibit temporary validation
loss increases in all three seeds. Their largest rises between adjacent
evaluation checkpoints are 3.82, 3.35, and 5.36 nats/token for seeds
101, 202, and 303, respectively. All later recover to finite terminal
losses. Figure~\ref{fig:tokens} shows the loss increases at the recorded
evaluation checkpoints.

The fraction of updates whose pre-clip gradient norm exceeds 1.0 is below
1\% for every AdamW arm. It is 98.57\% and 92.99\% for Transformer
Shampoo, and 100\% and 75.14\% for Mamba-2 Shampoo. Transformer K-FAC
clips on essentially every update, while Mamba-2 K-FAC clips on
11.73\% and 14.51\%. A common threshold therefore rescales gradients at
very different frequencies across optimizers. An arm that clips on nearly
every update receives a gradient of norm one whatever its raw magnitude,
so the Transformer K-FAC arms and three of the four Shampoo arms are in
effect normalized-gradient variants of the stated updates. We did not vary
the threshold, and these arms' results are conditional on it.

The largest mean peak allocated memory is 14.83 GiB, for Mamba-2 300M
K-FAC. PyTorch's allocated-memory counter measures live tensor storage;
allocator-reserved memory and total GPU process residency can be larger.
Every final run fits on a single GPU.

\subsection{Calibration cost}\label{sec:cost}
The 376 calibration runs process 13.96 billion training tokens and record
230.2 active GPU-hours. AdamW, Muon, and K-FAC each receive 92 runs;
Shampoo receives 100 because of the boundary extension. The 16 pilots
add 10.9 active GPU-hours. Including the final campaign, the recorded
total is 658.3 active GPU-hours across 440 completed planned runs.
Setup checks and discarded uncommitted work are outside this total.
Calibration accounts for about 35\% of the recorded total. The nine
follow-up runs of Section~\ref{sec:followup} add 47.2 active trainer
hours, part of them on a device shared by two runs. These totals exclude
them.

\section{Discussion and limitations}
Under the frozen protocol AdamW is the practical choice. No advanced arm
has lower validation loss at AdamW's completion time, and K-FAC's small
Mamba-2 validation gains take two to three times AdamW's training time
while the paired test differences vary in sign. The follow-up shows that
this conclusion does not extend to Muon. With its decay rescaled and
nothing else retuned, Muon is ahead of AdamW on both Transformers at equal
tokens and at equal time, with three seeds at 300M and one at 150M. On
Mamba-2 the same change removes Muon's deficit and leaves it level with
AdamW on one seed per size. The Transformer result agrees in direction with
\citet{wen2025fantastic}, who find tuned Muon faster than tuned AdamW from
0.1B to 1.2B parameters. The main-study Muon rows are best read as the
result of one decay setting. For Shampoo and K-FAC we have no comparable
correction. Their accumulated decay is at most 2.7, except for Shampoo on
the 300M Transformer at 9.0 (Table~\ref{tab:decay}), so decay is an
unlikely cause of their deficits in the other arms, but we did not test it.

Two features of the protocol contributed to the Muon result. First, calibration
held the advanced arms' decay coefficient at 0.1 as a common control. Under decoupled decay
the shrinkage per update is $\eta\lambda$, so optimizers with different
learning-rate scales receive different regularization from one coefficient.
\citet{liu2025muon} scale Muon's update so that it can share AdamW's
learning rate and decay. The implementation used here does not, and its
selected learning rates are 7 to 40 times AdamW's. Second, selection used
runs one eighth as long as the final runs, with the schedule compressed to
fit. Accumulated decay grows with run length: the selected Muon
configurations accumulate 1.1 to 4.5 at the selection budget and 9.0 to
35.9 at the final budget (Table~\ref{tab:decay}). The lower-rate follow-up
run shows one consequence, on single seeds. At the 16.8M-token screen, rate
0.04 was 0.095 nats/token better than rate 0.01 at the selected momentum; at
the final budget, rate 0.01 is 0.2889 better. Fixing $\eta\lambda$ across
optimizers or searching $\lambda$ for each, and selecting at the final
budget, would avoid both problems at a higher calibration cost.

The main models see about 3.5 training tokens per parameter at 150M and
1.8 at 300M. Longer schedules are needed to assess convergence and
asymptotic rankings. Compute-optimal language-model training studies
jointly vary model size and token budget \citep{hoffmann2022compute}; our
final token budget is fixed across the two model sizes. Batch size, warmup
duration, and clipping threshold are common controls. Their optimizer-specific effects would
require further tuning and ablations. The equal-time comparison likewise
uses schedules calibrated for a fixed token budget; optimizing schedules
for a time limit would address a separate experimental objective.

Runtime estimates depend on the implementation and hardware. Matrix roots
use FP64 eigendecompositions, and Mamba-2 uses an unfused projection path
for hook compatibility. Distributed or blocked preconditioners
\citep{anil2020scalable} and fully fused model implementations could change
the relative costs. Every update accumulates 16 single-sequence
microbatches under activation checkpointing, which keeps peak allocated
memory below 15 GiB on a 96 GB device. A faster forward and backward path
would shrink the cost common to all arms and leave each update's matrix
operations unchanged, so the time ratios in Table~\ref{tab:paired} likely
understate those of a throughput-optimized setup for Muon and Shampoo. Host
contention, scratch I/O, and job ordering also affect measurements on a
shared server.

The common parameter partition may be suboptimal for an individual
optimizer. AdamW updates 17\% to 26\% of parameters, depending on the model,
with settings taken from the full-model AdamW control. The approximate
natural-gradient update in K-FAC is confined to the selected linear
weights. Independent tuning of the fallback and changes to matrix
assignment would test the sensitivity of the results to these choices.
K-FAC's selected damping is the largest tested value on both Transformers
and the smallest on both Mamba-2 models, so its three-value grid did not
bracket an optimum in any arm.

The data consist of one FineWeb-Edu artifact, one tokenizer, and fixed
holdout prefixes. Near-duplicate documents may cross the normalized-text
split, and the tokenizer's incomplete provenance leaves possible overlap
with holdout text unresolved. Replication across independently prepared
corpora and downstream tasks would establish how broadly the findings
apply. With three seeds on a fixed artifact, the reported means and sample
SDs provide descriptive evidence about training variability. Statistical
claims about small loss differences require more replications and a
design that accounts for variation across documents.

Three ablations remain open. First, the output-only Muon assignment was
run once, at one size, without retuning (Section~\ref{sec:followup}). An
assignment comparison with its own learning-rate search at both sizes would
test the result of \citet{battalov2026mamba} under our setup. Second, our
K-FAC estimates its factors from labels sampled from the model. Using the
observed next tokens instead gives the empirical Fisher, which can differ
substantially from the model Fisher \citep{kunstner2019empirical}.
Comparing the two, and averaging more sampled labels per context, would
measure how much the curvature estimate matters. Third, a
clipping-threshold sweep would separate the optimizers from the
normalized-gradient regime in which several arms run. Any such follow-up
should fix its protocol in advance and evaluate on a fresh held-out sample,
since the present validation and test prefixes have informed these choices.

\section{Conclusion}
Under a protocol frozen before the final runs, AdamW gave the lowest
validation loss at its own completion time in four small language models,
and K-FAC's Mamba-2 gains did not repay their cost in time. The same
protocol placed Muon behind AdamW in three of the four models, and a post
hoc change to one untuned coefficient reversed that result on the 300M
Transformer at equal tokens and at equal time and, on one seed per size,
brought Muon level with AdamW on Mamba-2. The conclusions that survive
both parts concern cost and protocol. Shampoo and K-FAC took 1.4 to 5.3
times AdamW's training time, tuning took a third of the compute, rankings
moved between the selection budget and the final budget, and a common
weight-decay coefficient was not a controlled comparison once learning
rates differed by an order of magnitude. A tuned comparison of Muon and
AdamW at these scales needs the decay searched for each optimizer at the
final budget and a fresh held-out sample.

\ifanon\else
\subsubsection*{Acknowledgments}
The experiments used Chapman University's ml2 computing resources.
\fi

\subsubsection*{Code and data availability}
\ifanon
The training code and the optimizer implementations are public. Their
repository links and revision identifiers are withheld for double-blind
review and appear in the public version of this paper.
\else
The public training repository is
\href{https://github.com/kavinravi/optimizer_research}{kavinravi/optimizer\_research}.
The optimizer implementations are in
\href{https://github.com/kavinravi/pytorch-opt}{kavinravi/pytorch-opt}.
\fi
The analysis scripts, the generated tables, and compact records of the
follow-up runs are provided as supplementary files with this paper. The
study archive retains the frozen plan, raw metrics, configurations,
checkpoint inventory, data preparation procedure, and checksums. The
checkpoint archive has not been publicly deposited.

\bibliography{references}
\bibliographystyle{tmlr}

\clearpage
\appendix

\section{Search grids and final configurations}\label{app:search}
The initial learning-rate grids are listed below.
\begin{center}
\begin{tabular}{ll}
\toprule
Arm & Peak learning rates\\
\midrule
AdamW, Transformer & $\{10^{-4},3\cdot10^{-4},10^{-3},3\cdot10^{-3}\}$\\
AdamW, Mamba-2 & $\{3\cdot10^{-4},10^{-3},3\cdot10^{-3},6\cdot10^{-3}\}$\\
Muon & $\{0.005,0.01,0.02,0.04\}$\\
Shampoo & $\{0.001,0.003,0.01,0.03\}$\\
K-FAC & $\{0.0003,0.001,0.003,0.01\}$\\
\bottomrule
\end{tabular}
\end{center}
Each configuration also receives the two wider rates described in the main text.

AdamW configurations use $(\beta_2,\lambda)$ equal to $(0.95,0.1)$,
$(0.99,0.1)$, or $(0.95,0.01)$.
Muon tests momentum 0.9, 0.95, or 0.99.
Shampoo tests ungrafted updates with momentum 0 and refresh 10;
ungrafted updates with momentum 0.9 and refresh 50; and AdaGrad-grafted
updates with momentum 0.9 and refresh 50.
The second Shampoo configuration divides the listed rates by ten to account
for its unnormalized momentum accumulation.
K-FAC tests damping/refresh pairs $(10^{-4},10)$,
$(10^{-3},10)$, and $(10^{-2},50)$.
The additional Shampoo confirmation rates are $1/9000$ and $1/27000$.

\begin{table}[ht]
\centering\footnotesize
\caption{Selected final configurations. T and M denote Transformer and Mamba-2.
The fifth column gives $\beta_2$ for AdamW and momentum for the other
optimizers. Refresh counts optimizer updates. Matrix decay is 0.1 in the
advanced arms; the 150M Transformer AdamW control and its shared fallback
use decay 0.01. All other fallback decays are 0.1. Fallback $\beta_2$
equals that model's AdamW entry.}\label{tab:settings}
\begin{tabular}{lllllll}
\toprule
Model & Optimizer & Matrix LR & Fallback LR & $\mu$ / $\beta_2$ & Refresh & Damping / graft \\
\midrule
T 150M & AdamW & 0.001 & 0.001 & 0.95 & -- & -- \\
T 150M & Muon & 0.02 & 0.001 & 0.9 & -- & -- \\
T 150M & Shampoo & 0.000333 & 0.001 & 0.9 & 50 & adagrad \\
T 150M & K-FAC & 0.001 & 0.001 & 0.9 & 50 & 1e-02 \\
T 300M & AdamW & 0.001 & 0.001 & 0.99 & -- & -- \\
T 300M & Muon & 0.04 & 0.001 & 0.9 & -- & -- \\
T 300M & Shampoo & 0.01 & 0.001 & 0.0 & 10 & none \\
T 300M & K-FAC & 0.001 & 0.001 & 0.9 & 50 & 1e-02 \\
M 150M & AdamW & 0.003 & 0.003 & 0.95 & -- & -- \\
M 150M & Muon & 0.02 & 0.003 & 0.9 & -- & -- \\
M 150M & Shampoo & 0.003 & 0.003 & 0.0 & 10 & none \\
M 150M & K-FAC & 0.001 & 0.003 & 0.9 & 10 & 1e-04 \\
M 300M & AdamW & 0.001 & 0.001 & 0.95 & -- & -- \\
M 300M & Muon & 0.01 & 0.001 & 0.9 & -- & -- \\
M 300M & Shampoo & 0.000333 & 0.001 & 0.9 & 50 & adagrad \\
M 300M & K-FAC & 0.001 & 0.001 & 0.9 & 10 & 1e-04 \\
\bottomrule
\end{tabular}

\end{table}

Each arm has 18 screening/bracketing runs, four confirmation runs,
and one horizon run before the extension, totaling 23. The two affected
Shampoo arms receive four additional confirmation runs each.
The final plan was frozen before the new seeds began; its identifier is
\begin{quote}\small
\artifactid{79d8c1b8fe69ee9d5004c410e2896e2ef9419f42985c91365742bc1f7f452ce7}
\end{quote}
The full configuration files preserve exact settings; rates in
Table~\ref{tab:settings} are rounded for display.

\FloatBarrier
\Needspace{20\baselineskip}
\section{Paired terminal differences}
\begin{table}[ht]
\centering\small
\caption{Advanced arm minus paired AdamW loss, mean $\pm$ sample SD over
three seeds. Time ratio is the mean of seed-wise training-time ratios.
Negative loss differences favor the advanced arm.}\label{tab:paired}
\begin{tabular}{lllll}
\toprule
Model & Optimizer & $\Delta L_{\rm val}$ & $\Delta L_{\rm test}$ & Time ratio \\
\midrule
T 150M & Muon & $-0.0177 \pm 0.0038$ & $-0.0098 \pm 0.0057$ & 1.13 \\
T 150M & Shampoo & $0.0322 \pm 0.0098$ & $0.0310 \pm 0.0079$ & 1.50 \\
T 150M & K-FAC & $0.4263 \pm 0.0082$ & $0.4244 \pm 0.0098$ & 1.49 \\
T 300M & Muon & $0.2233 \pm 0.0084$ & $0.2361 \pm 0.0102$ & 1.19 \\
T 300M & Shampoo & $0.1776 \pm 0.0047$ & $0.1872 \pm 0.0061$ & 5.26 \\
T 300M & K-FAC & $0.4367 \pm 0.0008$ & $0.4372 \pm 0.0036$ & 1.92 \\
M 150M & Muon & $0.1199 \pm 0.0017$ & $0.1288 \pm 0.0070$ & 1.06 \\
M 150M & Shampoo & $0.0579 \pm 0.0040$ & $0.0597 \pm 0.0065$ & 1.91 \\
M 150M & K-FAC & $-0.0010 \pm 0.0019$ & $-0.0002 \pm 0.0023$ & 1.98 \\
M 300M & Muon & $0.0370 \pm 0.0009$ & $0.0470 \pm 0.0015$ & 1.10 \\
M 300M & Shampoo & $0.1769 \pm 0.0028$ & $0.1892 \pm 0.0031$ & 1.40 \\
M 300M & K-FAC & $-0.0055 \pm 0.0021$ & $-0.0005 \pm 0.0035$ & 2.85 \\
\bottomrule
\end{tabular}

\end{table}

\FloatBarrier
\section{Frozen loss targets}\label{app:targets}
\begin{table}[ht]
\centering\small
\caption{First observed crossing of the target fixed from horizon runs.
Times and token counts are averaged across the three reaching seeds.
Validation occurs every 4,194,304 training tokens, so crossings have
that token-grid resolution.}
\begin{tabular}{llllll}
\toprule
Model & Optimizer & Target & Reached & Tokens, M & Train h \\
\midrule
T 150M & AdamW & 4.5 & 3/3 & 75.5 & 0.36 \\
T 150M & Muon & 4.5 & 3/3 & 55.9 & 0.30 \\
T 150M & Shampoo & 4.5 & 3/3 & 58.7 & 0.42 \\
T 150M & K-FAC & 4.5 & 3/3 & 191.5 & 1.38 \\
T 300M & AdamW & 4.3 & 3/3 & 88.1 & 0.52 \\
T 300M & Muon & 4.3 & 3/3 & 202.7 & 1.43 \\
T 300M & Shampoo & 4.3 & 3/3 & 181.8 & 5.70 \\
T 300M & K-FAC & 4.3 & 3/3 & 190.1 & 2.18 \\
M 150M & AdamW & 3.8 & 3/3 & 216.7 & 2.73 \\
M 150M & Muon & 3.8 & 3/3 & 356.5 & 4.72 \\
M 150M & Shampoo & 3.8 & 3/3 & 264.2 & 6.33 \\
M 150M & K-FAC & 3.8 & 3/3 & 195.7 & 4.85 \\
M 300M & AdamW & 3.7 & 3/3 & 211.1 & 3.25 \\
M 300M & Muon & 3.7 & 3/3 & 311.8 & 5.32 \\
M 300M & Shampoo & 3.7 & 3/3 & 265.6 & 5.76 \\
M 300M & K-FAC & 3.7 & 3/3 & 218.1 & 9.59 \\
\bottomrule
\end{tabular}

\end{table}

\FloatBarrier
\Needspace{24\baselineskip}
\section{Clipping and allocated memory}
\begin{table}[ht]
\centering\small
\caption{Mean fraction of the 16,384 updates per seed with pre-clip
gradient norm above 1.0, and mean peak PyTorch allocated GPU memory.
These diagnostics were summarized after the final runs.}
\begin{tabular}{llll}
\toprule
Model & Optimizer & Clipped updates, \% & Peak allocated GiB \\
\midrule
T 150M & AdamW & 0.46 & 3.83 \\
T 150M & Muon & 36.86 & 3.40 \\
T 150M & Shampoo & 98.57 & 7.07 \\
T 150M & K-FAC & 99.98 & 8.23 \\
T 300M & AdamW & 0.55 & 6.25 \\
T 300M & Muon & 10.06 & 5.31 \\
T 300M & Shampoo & 92.99 & 11.56 \\
T 300M & K-FAC & 100.00 & 14.71 \\
M 150M & AdamW & 0.28 & 3.87 \\
M 150M & Muon & 1.54 & 3.46 \\
M 150M & Shampoo & 100.00 & 6.37 \\
M 150M & K-FAC & 11.73 & 8.31 \\
M 300M & AdamW & 0.95 & 6.41 \\
M 300M & Muon & 6.16 & 5.45 \\
M 300M & Shampoo & 75.14 & 13.64 \\
M 300M & K-FAC & 14.51 & 14.83 \\
\bottomrule
\end{tabular}

\end{table}

\FloatBarrier
\section{Compute costs and active-time curves}
\begin{table}[!ht]
\centering\small
\caption{Recorded cost of completed planned runs. Calibration includes
the eight additional Shampoo confirmation runs. Active time excludes
queueing, downtime, setup checks, and discarded uncommitted work.
Pilot and calibration costs are reported separately from final-run timing.}
\begin{tabular}{lllll}
\toprule
Stage & Optimizer & Runs & Tokens, B & Active GPU h \\
\midrule
Pilot & AdamW & 4 & 0.134 & 1.4 \\
Pilot & Muon & 4 & 0.134 & 1.5 \\
Pilot & Shampoo & 4 & 0.134 & 3.9 \\
Pilot & K-FAC & 4 & 0.134 & 4.1 \\
Calibration & AdamW & 92 & 3.355 & 33.6 \\
Calibration & Muon & 92 & 3.355 & 36.4 \\
Calibration & Shampoo & 100 & 3.892 & 82.1 \\
Calibration & K-FAC & 92 & 3.355 & 78.1 \\
Final & AdamW & 12 & 6.442 & 63.9 \\
Final & Muon & 12 & 6.442 & 70.3 \\
Final & Shampoo & 12 & 6.442 & 138.7 \\
Final & K-FAC & 12 & 6.442 & 144.3 \\
\bottomrule
\end{tabular}

\end{table}
\begin{figure}[ht]
\centering
\includegraphics[width=\linewidth]{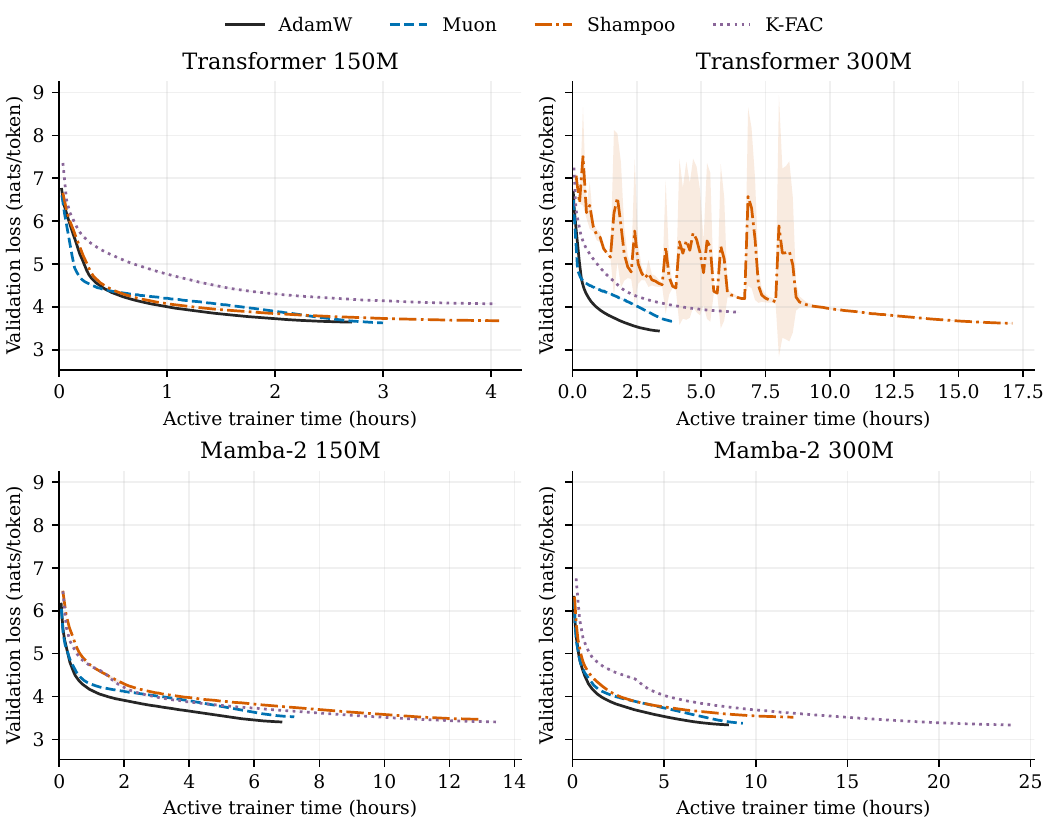}
\caption{Validation loss against active trainer time, including evaluation
and checkpoint overhead. Aggregation follows Figure~\ref{fig:time}.}
\end{figure}

\FloatBarrier
\section{Follow-up runs}\label{app:followup}
The follow-up runs in Section~\ref{sec:followup} use the main study's
prepared data, tokenizer, Python environment, and training code. Each run's
recorded data identifier and source hashes equal the main study's, and its
initial weights equal those of the main-study runs for the same model and
seed. A run's configuration equals the paired main-study Muon configuration
except for the matrix decay, the peak matrix learning rate, or the matrix
selection, as listed in Table~\ref{tab:followup}. The matched decay values
are 0.0005 and 0.0025 for the 150M and 300M Transformers and 0.015 and 0.01
for the 150M and 300M Mamba-2 models. The fallback group keeps the AdamW
control's learning rate, $\beta_2$, and decay in every run.

The follow-up ran in December 2026 on the same server. It used all four of
the server's GPUs, which are one model; the main study's final runs used two
of them. The NVIDIA driver was 595.99.02, against 595.91.07 in the main
study's final preflight. The
PyTorch build and the package versions recorded by each run equal those of
the paired main-study run. Up to five runs were active at once on the four
GPUs, and the two matched-decay, two-projection Mamba-2 runs shared one
device for 7.6 hours. We therefore tabulate no follow-up training times and
use the main-study Muon clocks for the equal-time comparison. On their own
clocks, which include the slowdown from sharing, those two runs are 0.0322
and 0.0349 nats/token behind AdamW at its completion time, against 0.0019
ahead and 0.0189 behind on the main-study clocks. No other follow-up run
shared a device. No follow-up run was interrupted or resumed. The script
that encodes the matched-decay rule was written before the first run
started. The list of nine runs was last written two minutes after the first
three runs started, when they had processed about 1\% of their tokens. Before writing Table~\ref{tab:followup}, the script
\texttt{paper/analyze\_followup.py} checks each run's token budget,
evaluation grid, single terminal test evaluation, initial-weight hash, data
and source identity, parameter routing, and configuration differences. The
supplementary files contain one record per run with its configuration,
identity hashes, and every validation and test evaluation.

\begin{table}[ht]
\centering\small
\caption{Matrix weight decay of the selected main-study configurations.
$\eta$ is the peak matrix learning rate and $\lambda$ the decay coefficient.
The ratio divides $\eta\lambda$ by the AdamW control's value for the same
model. The last two columns sum the scheduled learning rate over the
updates of a 67.1M-token selection run and of a 536.9M-token final run, and
multiply by $\lambda$.}\label{tab:decay}
\begin{tabular}{llrrrrr}
\toprule
Model & Optimizer & $\eta$ & $\lambda$ & $\eta\lambda$ ratio & 67.1M & 536.9M \\
\midrule
T 150M & AdamW & 0.001 & 0.01 & 1.0 & 0.01 & 0.09 \\
T 150M & Muon & 0.02 & 0.1 & 200 & 2.25 & 17.97 \\
T 150M & Shampoo & 0.000333 & 0.1 & 3.3 & 0.04 & 0.30 \\
T 150M & K-FAC & 0.001 & 0.1 & 10 & 0.11 & 0.90 \\
\midrule
T 300M & AdamW & 0.001 & 0.1 & 1.0 & 0.11 & 0.90 \\
T 300M & Muon & 0.04 & 0.1 & 40 & 4.49 & 35.95 \\
T 300M & Shampoo & 0.01 & 0.1 & 10 & 1.12 & 8.99 \\
T 300M & K-FAC & 0.001 & 0.1 & 1.0 & 0.11 & 0.90 \\
\midrule
M 150M & AdamW & 0.003 & 0.1 & 1.0 & 0.34 & 2.70 \\
M 150M & Muon & 0.02 & 0.1 & 6.7 & 2.25 & 17.97 \\
M 150M & Shampoo & 0.003 & 0.1 & 1.0 & 0.34 & 2.70 \\
M 150M & K-FAC & 0.001 & 0.1 & 0.3 & 0.11 & 0.90 \\
\midrule
M 300M & AdamW & 0.001 & 0.1 & 1.0 & 0.11 & 0.90 \\
M 300M & Muon & 0.01 & 0.1 & 10 & 1.12 & 8.99 \\
M 300M & Shampoo & 0.000333 & 0.1 & 0.3 & 0.04 & 0.30 \\
M 300M & K-FAC & 0.001 & 0.1 & 1.0 & 0.11 & 0.90 \\
\bottomrule
\end{tabular}

\end{table}

\section{Hidden-matrix norms}\label{app:norms}
Table~\ref{tab:norms} summarizes the hidden weight matrices in the seed-101
terminal checkpoints. For each matrix we compute the spectral norm and the
stable rank $\|W\|_F^2/\|W\|_2^2$, and report medians over layers.
Where Muon updates every listed matrix, the median stable rank is 128 to
184 under every decay setting, against 20 to 62 for AdamW. The decay
setting changes the scale of Muon's matrices and leaves their stable rank
high. In the output-only run the AdamW fallback updates the
input projections, which end near the AdamW control's norm.

\begin{table}[ht]
\centering\small
\caption{Median spectral norm of each hidden-matrix type at the end of
training, seed 101. The Transformer columns are the attention input
projection, attention output projection, and the two feedforward
matrices; the Mamba-2 columns are the mixer input and output projections.
The last column is the median stable rank over the listed types.}\label{tab:norms}
\begin{tabular}{llrrrrr}
\toprule
Model & Run & QKV / in & Attn.\ out / out & FFN up & FFN down & Stable rank \\
\midrule
T 150M & AdamW & 18.74 & 8.05 & 29.59 & 17.67 & 20 \\
 & Muon, main study & 1.38 & 0.68 & 2.10 & 1.04 & 131 \\
 & Muon, matched decay & 18.77 & 9.45 & 25.49 & 13.88 & 128 \\
\midrule
T 300M & AdamW & 16.08 & 6.50 & 26.56 & 15.62 & 23 \\
 & Muon, main study & 1.66 & 0.80 & 2.53 & 1.19 & 153 \\
 & Muon, matched decay & 24.75 & 12.03 & 35.40 & 18.41 & 160 \\
 & Muon, no decay & 40.42 & 20.26 & 56.87 & 29.77 & 158 \\
 & Muon, peak rate 0.01 & 1.21 & 0.60 & 1.82 & 0.90 & 164 \\
\midrule
M 150M & AdamW & 19.05 & 10.24 & -- & -- & 58 \\
 & Muon, main study & 1.83 & 0.87 & -- & -- & 149 \\
 & Muon, matched decay & 7.96 & 4.14 & -- & -- & 131 \\
 & Muon, matched decay, output only & 18.67 & 3.83 & -- & -- & 94 \\
\midrule
M 300M & AdamW & 16.03 & 7.87 & -- & -- & 62 \\
 & Muon, main study & 1.61 & 0.80 & -- & -- & 172 \\
 & Muon, matched decay & 7.36 & 3.96 & -- & -- & 184 \\
\bottomrule
\end{tabular}

\end{table}

\FloatBarrier
\section{Reproducibility and recovery}\label{app:repro}
The prepared-data identifier is
\begin{quote}\small
\artifactid{9b1235385999221d1485110ca80c1347958b8e695a37f32e65459641f4f78669}
\end{quote}
The tokenizer SHA-256 is
\begin{quote}\small
\artifactid{ac598311c740d555cb6f4f63c1a3cdd4d4cf63b7f61685481512ab6e4910517b}
\end{quote}
The historical tokenizer training procedure and its provenance limits are preserved
with the paper's source in
\nolinkurl{paper/provenance/tokenizer-training.txt}.

The training repository revision is
\artifactid{e2b716a71f33e0ca606fdc456ba0357895fef762};
the optimizer repository pin is
\artifactid{b58ab855d6154b050e5bcc115be62a45ff24a469}.
Per-run metadata also records hashes of the training modules and optimizer
package, initial weights, parameter routing, and the software stack.
The recorded training-source identity remains fixed across documentation
revisions. The final preflight records NVIDIA driver 595.91.07; the record
from before the server's relocation has 595.84.

The analysis checks all 48 complete token budgets, all 16,384 train
updates and 129 validation records per run, one terminal test evaluation
per run, paired initial-weight hashes, named parameter assignments,
the common data/code identity, and a common final hardware/software type.
Group order in optimizer state is immaterial to the named routing check.
The empirical results tables and plots are generated from the archived JSONL
and JSON files by \texttt{paper/analyze.py}. The generated audit file
records input hashes. The archive retains full terminal resume states
for every final run, all selected calibration checkpoints, and all
non-checkpoint experiment outputs.

Two final runs were interrupted when the server was relocated.
An abrupt outage can leave metrics beyond the last committed checkpoint.
The resume procedure preserves these rows in separate discarded-tail
files, truncates the active log to its committed byte offset, and
restores model, optimizer, sampler, schedule, and RNG state. Only the
committed trajectory enters the paper's curves and clocks.
\end{document}